\documentclass{article}
\usepackage[T1]{fontenc}
\usepackage{icomp2026_conference,times}
\icompfinalcopy
\usepackage{amsmath,amssymb,amsfonts,booktabs,graphicx,microtype}
\usepackage{hyperref,url,placeins,float,array}
\hypersetup{hidelinks,hypertexnames=false,pdftitle={Tokenizer Choice and the Measured AdamW--SGD Gap in Small Language Models},pdfkeywords={tokenization, optimization, language modeling, AdamW, SGD}}
\title{Tokenizer Choice and the Measured AdamW--SGD Gap in Small Language Models}
\author{Anastasiia Barkina, Arsenii Varaksin, Dmitrii Koptev, Dmitrii Rovnyago, Vitalii Antipovich
\thanks{The authors contributed equally to this work.} \\
\normalfont Faculty of Computer Science\\
  \normalfont HSE University, Moscow, Russia
}
\begin{document}
\maketitle
\renewcommand{\headrulewidth}{0pt}
\begin{abstract}
Token-frequency imbalance is one proposed reason AdamW outperforms SGD in language modeling. We examine how tokenizer choice changes the measured SGD-minus-AdamW validation-loss gap in a small GPT-2 model on TinyStories and WikiText-103. Defining rare tokens as a fixed fraction of the vocabulary selects very different shares of token occurrences. We instead use five common limits on the share of training-token occurrences assigned to rare types. At 10,000 steps, Standard BPE has larger rare-target gaps than Shifted and boundary-free BPE at every limit, on both corpora and in all three seeds. At the 1\% limit on TinyStories, the gaps are 2.00, 0.44, and 0.47 nats per selected target, respectively. Both variants nevertheless have larger mean whole-validation per-target gaps at this horizon. On TinyStories spans labeled rare by one tokenizer but frequent by another, the larger gap per source byte is associated with the tokenizer using rare tokens. Fresh runs also show smaller rare-to-frequent relative parameter updates under Standard than Shifted BPE. Tokenization changes prediction units and modeled information, so these diagnostics neither rank common-text quality nor isolate a frequency mechanism. A smaller rare-target gap is therefore not, by itself, evidence of better optimization.
\end{abstract}

\section{Introduction}

Adam-family optimizers often outperform stochastic gradient descent (SGD) in language-model training. Controlled experiments identify heavy-tailed class imbalance as one contributor: gradient descent can make slower progress on low-frequency classes than on frequent ones, while Adam is less affected~\citep{kunstner2024heavy}. A linear-bigram analysis studies this dependence for gradient descent and sign descent under power-law token frequencies~\citep{kunstner2025scaling}. The comparison also depends on tuning, batch size, and effective learning rate~\citep{sreckovic2025batch,glentis2026effectivelr}. A broader empirical study finds that no single factor explains the gap across its settings, including cases where Adam retains an advantage under a near-uniform vocabulary distribution~\citep{zhang2026beyond}.

The tokenizer determines the prediction classes seen by a language model. BPE~\citep{sennrich2016neutral} and Unigram~\citep{kudo2018subword} produce different vocabularies and frequency distributions; subword regularization~\citep{provilkov2020bpedropout,cognetta2024distributional} and relaxed pre-tokenization boundaries~\citep{schmidt2025boundlessbpe} change these further. Vocabulary size can also shift loss between frequent and rare words~\citep{chung2025exploiting}. Tokenizer choice is therefore relevant to optimizer comparisons, but changing tokenization changes more than frequency: it changes prediction units, contexts, and the amount of text retained under a token budget. A natural diagnostic is the rare-target gap: the difference between SGD's and AdamW's mean validation loss on positions whose next token is rare. A smaller rare-target gap under another tokenizer may simply reflect a different selected population or learning problem.

We ask: \emph{how sensitive is the measured AdamW--SGD gap to tokenizer choice and to the definition of rarity?} We train a four-layer GPT-2 model on two corpora with five tokenizers, focusing on Standard BPE and two variants with flatter token distributions: Shifted BPE, which applies BPE within fixed four-character chunks, and a boundary-free byte-level BPE whose merges can cross spaces. We make three observations:
\begin{itemize}
\item \textbf{The comparison depends on how rare tokens are defined.} Taking a fixed fraction of the vocabulary as rare selects very different shares of the text for different tokenizers. When the rare sets instead use common upper limits on their shares of training-token occurrences (0.1--10\%), Standard BPE has larger rare-target gaps than both variants on both corpora and in all three seeds; the Standard--Shifted ordering also holds relative to AdamW's rare-token loss (Sections~\ref{sec:populations}--\ref{sec:mass}).
\item \textbf{Smaller rare-target gaps need not mean smaller overall gaps.} At 10,000 steps, both variants have larger mean whole-validation gaps. On TinyStories source spans labeled rare by one tokenizer but frequent by another, the tokenizer using rare tokens has the larger gap per source byte (Section~\ref{sec:overall}).
\item \textbf{Rare embedding rows get relatively smaller updates under Standard BPE.} Measured over training steps, rare embedding rows change much less relative to frequent rows under Standard BPE than under Shifted BPE. Batch size, SGD learning rate, and Shifted BPE's window width change the loss gaps (Sections~\ref{sec:updates}--\ref{sec:settings}).
\end{itemize}
Changing tokenization changes more than frequency; we therefore interpret these results as recipe-specific diagnostics.


\section{Experimental setup}
\label{sec:setup}

\paragraph{Data.}
For each seed, we shuffle the training split, retain up to 200,000 texts, and use the first 50,000 to train every tokenizer and estimate token frequencies. Validation uses 10,000 TinyStories texts~\citep{eldan2023tinystories} or all 3,760 WikiText-103 validation rows~\citep{merity2017pointer}. All tokenizers lowercase their input and target 10,000 IDs; TinyStories Unigram realizes 7,933.

\paragraph{Tokenizers.}
Standard BPE and Unigram use Hugging Face's \texttt{Whitespace} pre-tokenizer, which discards whitespace. Byte-Level BPE uses the ByteLevel pre-tokenizer with its regex split. Our boundary-free variant disables that split (\texttt{use\_regex=False}, \texttt{add\_prefix\_space=True}), allowing ordinary BPE merges across whitespace. It is motivated by BoundlessBPE~\citep{schmidt2025boundlessbpe} but implements neither its selective supermerges nor its deletion step.

Shifted BPE divides each non-newline span into consecutive, nonoverlapping chunks of at most four characters: the regex \verb|.{1,4}| is matched from the start of the span, and BPE merges never cross chunk boundaries. The saved tokenizer uses the same rule on new text. We do not claim width four is optimal; Section~\ref{sec:settings} tests widths 3, 4, 5, and 8. Appendix~\ref{app:repro} provides the implementation and segmentation-rate diagnostics.

\paragraph{Training.}
In the main grid, each tokenizer is paired with AdamW~\citep{loshchilov2019decoupled} (peak learning rate $3\times10^{-4}$, weight decay 0.05) and SGD with momentum 0.9 (peak learning rate 0.1, no weight decay) in a GPT-2 model~\citep{radford2019language} with four layers, four attention heads, hidden width 256, and tied input/output embeddings. Main-grid runs use batch size 64, 10,000 steps, 128-token sequences, gradient clipping at global norm 1, a cosine schedule with 5\% warmup, and the final checkpoint. Within a seed and tokenizer, both optimizers see the same data and token IDs. The fixed step budget does not equalize tokens, bytes, or compute across tokenizers. Seeds 42--44 resample the training texts (and TinyStories validation texts) and retrain the tokenizers.

\paragraph{Rare-target gap.}
Let $t_i$ be a scored, non-padding validation target and $\ell_i(\theta)=-\log p_\theta(t_i\mid t_{<i})$. For a rare set $R$ of token IDs, we report the conditional mean cross-entropy over rare targets and the optimizer gap
\begin{equation}
L_{R}(\theta)=
\frac{\sum_i {\bf1}[t_i\in R]\,\ell_i(\theta)}
     {\sum_i {\bf1}[t_i\in R]},\qquad
\Delta_{R}=L_{R}(\theta_{\rm SGD})-L_{R}(\theta_{\rm AdamW}).
\label{eq:rare}
\end{equation}
Losses in Eq.~(\ref{eq:rare}) are in nats per selected target. Each optimizer gap is SGD minus AdamW; a positive gap favors AdamW. The relative gap is $100\Delta_R / L_R(\theta_{\rm AdamW})$, expressed as a percentage. Within a tokenizer both optimizers are scored on identical targets, so $\Delta_R$ is a paired comparison. Across tokenizers the target IDs, contexts, and events differ, so differences in $\Delta_R$ describe how the diagnostic changes with the representation, not a comparison on common text. $L_R$ is a conditional mean and can exceed the overall validation loss. If $q_R$ is the fraction of validation targets in $R$, the whole-validation gap decomposes exactly as $\Delta_{\rm all}=q_R\Delta_R+(1-q_R)\Delta_{\neg R}$, so a large gap on a small population can coexist with a small overall gap.

\paragraph{Rarity rules.}
We compare three rules, all computed from full encodings of the 50,000 frequency texts and all evaluated on each tokenizer's own validation targets after truncation. (i)~The \emph{original rule} takes the lowest-count $\lfloor 0.2|V|\rfloor$ IDs of the full vocabulary, including IDs never seen in the frequency sample. (ii)~\emph{Mass budgets} sort observed IDs by (count, ID) and take the longest prefix whose cumulative share of training-token occurrences is at most $q\in\{0.1,0.3,1,3,10\}\%$. (iii)~\emph{Type fractions} take the bottom 5, 10, 20, or 40\% of observed types. The cutoffs were fixed after inspecting the 1\% budget but before evaluating the full grid. The mass-budget and type-fraction analyses re-evaluate saved checkpoints, accepting a checkpoint only when its tokenizer and re-evaluated losses match the saved training-time values (Appendix~\ref{app:repro}). A common budget bounds occurrence mass; it does not make the realized masses or the selected text identical.

\paragraph{Measuring actual updates.}
Gradient norms do not determine parameter changes under an adaptive optimizer. We therefore trained fresh TinyStories models (Standard and Shifted BPE, both optimizers, seeds 42--44, the recipe above) and recorded, at 20 prespecified steps between 500 and 10,000, the relative change of each embedding row across the actual optimizer step, $r_{i}=\|W_i^{\rm after}-W_i^{\rm before}\|_2/\|W_i^{\rm before}\|_2$. The statistic is the mean $r$ over rare rows divided by the mean $r$ over an equally sized, disjoint set of the most frequent observed rows, summarized by its median over the 20 steps. These 12 runs are separate from the checkpoints used elsewhere. Because the embeddings are tied, each row's update combines input-lookup and output-softmax gradients.

\section{Results}

\subsection{A vocabulary fraction selects very different rare sets}
\label{sec:populations}

\begin{table}[t]
\centering
\small
\caption{The original rule (bottom 20\% of each tokenizer's vocabulary, seed 42): share of training-token occurrences covered by the rare set, number of validation targets it selects, and the conditional rare-target gap (SGD minus AdamW, nats). Each tokenizer's targets are its own prediction events.}
\label{tab:original}
\begin{tabular}{llrrr}
\toprule
Corpus & Tokenizer & Training mass (\%) & Val.\ targets & $\Delta_{R}$ \\
\midrule
TinyStories & Standard BPE & 0.0614 & 810 & 1.597 \\
 & Byte-Level BPE & 0.0729 & 972 & 2.069 \\
 & Unigram & 0 & 4 & $-2.343$ \\
 & Shifted BPE & 2.2217 & 27,046 & 0.376 \\
 & Boundary-free BPE & 3.5133 & 38,643 & 0.302 \\
\midrule
WikiText-103 & Standard BPE & 1.5025 & 2,441 & 0.633 \\
 & Byte-Level BPE & 1.7335 & 3,146 & 0.444 \\
 & Unigram & 0.6763 & 1,104 & 0.794 \\
 & Shifted BPE & 3.0846 & 5,828 & 0.215 \\
 & Boundary-free BPE & 3.5894 & 6,228 & 0.220 \\
\bottomrule
\end{tabular}

\end{table}

Table~\ref{tab:original} applies the original rule at seed 42. On TinyStories, the Standard BPE rare set covers 0.061\% of training-token occurrences and 810 validation targets; for Shifted BPE it covers 2.22\% and 27,046 targets. Standard's set contains 658 IDs never seen in the frequency sample, Shifted's only 11. For Unigram, all 1,586 rare IDs are unseen and only four validation targets fall in the set, so its negative gap ($-2.343$) is an average over four positions; under the 1\% mass budget below, Unigram's gap is $+1.221$ over 12,094 targets. Weighting each conditional gap by its share of validation targets reverses the Standard--Shifted ordering: the rare set's contribution to the overall gap, $q_R\Delta_R$, is 0.00103 for Standard and 0.00804 for Shifted, against conditional gaps of 1.597 and 0.376. For token length, the 95th percentile of source-text spans covered by rare targets is 7 versus 4 Unicode code points on TinyStories and 10 versus 4 on WikiText-103 (Standard versus Shifted). The original rule thus compares a sparse tail containing sample-unseen types under Standard BPE with a much larger and more frequent population under Shifted BPE. We next use common training-token-mass budgets.

\subsection{At matched budgets, Standard BPE has the larger rare-target gap}
\label{sec:mass}

\begin{figure}[t]
\centering
\includegraphics[width=\linewidth]{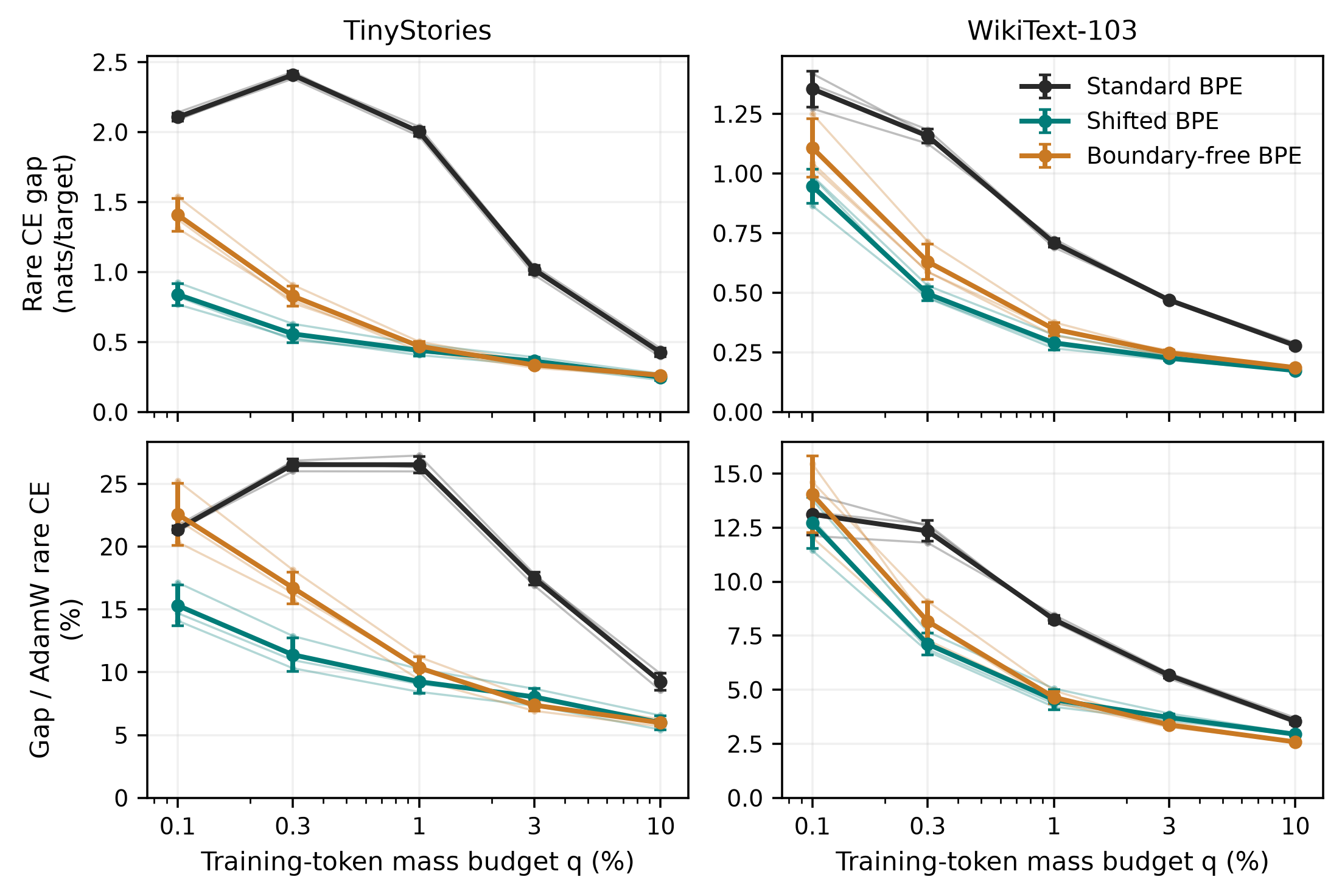}
\caption{Conditional rare-target gaps (SGD minus AdamW) under the mass-budget rule. Top: absolute gap. Bottom: gap as a percentage of the AdamW rare-target loss. Thick lines are three-seed means with sample-SD bars; thin lines are individual seeds. Each tokenizer is evaluated on its own targets.}
\label{fig:mass}
\end{figure}

Figure~\ref{fig:mass} evaluates the mass-budget rule for Standard BPE and the two variants, Shifted and boundary-free BPE, at all three seeds on both corpora. Standard's absolute gap exceeds both variants' in all 30 corpus--seed--budget cells. Normalized by the AdamW rare loss, Standard exceeds Shifted in all 30 cells and boundary-free in 26; the four exceptions are all at the sparsest 0.1\% budget. These 30 cells are six corpus--seed settings at five nested budgets, not independent replications. The ordering between Shifted and boundary-free BPE varies. At the 1\% budget, the three-seed mean gaps are 2.003, 0.441, and 0.471 nats on TinyStories and 0.710, 0.290, and 0.348 on WikiText-103 (Standard, Shifted, boundary-free; Table~\ref{tab:overall}), where each set holds about 1\% of validation targets for every tokenizer.

The ordering is not invariant to the rarity rule. Under the sparsest type-fraction rule (bottom 5\% of observed types), Standard's absolute gap falls below boundary-free's on TinyStories seeds 42 and 44 (0.653 versus 0.727 and 0.621 versus 0.701) and below Shifted's on WikiText-103 seed 43 (0.633 versus 0.758). In these cases, Standard's rare set contains only 171, 155, and 111 validation targets, against 4,102, 4,745, and 268 for the other tokenizer. All 162 gaps across the mass-budget and type-fraction rules are positive. Recomputing the 1\% masks from supervised targets after the 128-token cap changes the selected types but preserves the Standard--Shifted ordering at seed 42 (Appendix~\ref{app:repro}). The 1\%-mass ordering also survives normalization by the source bytes covered by the respective rare targets: three-seed gaps are 0.34/0.12/0.07 nats per byte on TinyStories and 0.13/0.08/0.06 on WikiText-103 (Standard/Shifted/boundary-free). This changes the normalization, not the separately selected text; the shared-span analysis in Section~\ref{sec:overall} answers a different comparison.

\subsection{Smaller rare-target gaps do not imply smaller overall gaps}
\label{sec:overall}

\begin{table}[t]
\centering
\small
\setlength{\tabcolsep}{3.9pt}
\caption{SGD-minus-AdamW gaps at 10,000 steps: three-seed means, with sample SD for the gaps in nats per target. Columns report the 1\%-mass rare-target gap (absolute and relative to AdamW), the original-rule gap, and the whole-validation gap. These are held-out per-target diagnostics, not bits per byte or common-text quality scores. $^\dagger$Two seeds; seed 43 fails the identity check. TinyStories Unigram's original rule selects only 4--6 targets per seed. Per-seed values are in Appendix~\ref{app:repro}.}
\label{tab:overall}
\begin{tabular}{llcccc}
\toprule
 & & \multicolumn{2}{c}{Rare-target gap, 1\% mass} & Original-rule & Whole-validation \\
Corpus & Tokenizer & nats & \% of AdamW & gap & gap \\
\midrule
TinyStories & Standard BPE & $2.003\pm0.034$ & 26.5 & $1.701\pm0.094$ & $0.0616\pm0.0085$ \\
 & Byte-Level BPE & $1.941\pm0.042$ & 26.7 & $2.005\pm0.086$ & $0.0554\pm0.0043$ \\
 & Unigram & $1.177\pm0.055$ & 19.4 & $-1.520\pm0.762$ & $0.0371\pm0.0069$ \\
 & Shifted BPE & $0.441\pm0.041$ & 9.3 & $0.386\pm0.033$ & $0.0668\pm0.0056$ \\
 & Boundary-free BPE & $0.471\pm0.032$ & 10.4 & $0.324\pm0.019$ & $0.1445\pm0.0088$ \\
\midrule
WikiText-103 & Standard BPE & $0.710\pm0.018$ & 8.3 & $0.604\pm0.032$ & $0.0589\pm0.0041$ \\
 & Byte-Level BPE & $0.653\pm0.055$ & 8.4 & $0.528\pm0.074$ & $0.0620\pm0.0032$ \\
 & Unigram$^\dagger$ & $0.743\pm0.041$ & 7.3 & $0.759\pm0.050$ & $0.0746\pm0.0015$ \\
 & Shifted BPE & $0.290\pm0.030$ & 4.5 & $0.225\pm0.012$ & $0.1151\pm0.0053$ \\
 & Boundary-free BPE & $0.348\pm0.028$ & 4.6 & $0.237\pm0.016$ & $0.0977\pm0.0063$ \\
\bottomrule
\end{tabular}

\end{table}

Table~\ref{tab:overall} places the rare-target gaps next to the whole-validation gaps of the same checkpoints. At 10,000 steps, both variants have larger mean whole-validation gaps than Standard BPE on both corpora: 0.067 and 0.145 versus 0.062 on TinyStories, and 0.115 and 0.098 versus 0.059 on WikiText-103. Because the 1\% sets hold about 1\% of validation targets, the remaining targets dominate the overall gap: at seed 42 on WikiText-103, the gap on non-rare targets is 0.056 for Standard and 0.119 for Shifted. A smaller conditional tail gap therefore does not imply a smaller optimizer gap on the whole prediction task, and it should not be read as an optimization improvement. Table~\ref{tab:overall} also reports Byte-Level BPE and Unigram; neither is part of the five-budget comparison. The overall ordering depends on the horizon. In a separate seed-42 TinyStories run with a 20,000-step schedule, Standard and Shifted have nearly equal whole-validation gaps (0.034 nats per target each), while their 1\%-mass rare gaps remain different (1.731 versus 0.342). This single-seed check does not include boundary-free BPE (Appendix~\ref{app:repro}).

\paragraph{Reweighting improves rare targets for both optimizers but widens the gap.}
The reweighting experiment makes a related distinction within Standard BPE. Additively smoothed inverse-frequency weights (moderate: exponent 0.3, cap 10; strong: exponent 0.6, cap 20; normalized over active batch tokens) lower rare-target loss for both optimizers, but more for AdamW: the rare gap increases from 1.597 to 2.665 and 2.648 (Table~\ref{tab:reweight}). Whole-validation loss improves for both. Learning rates were retuned by a short validation sweep (AdamW $6\times10^{-4}$, SGD 0.2), using the reported validation split, so this is not a single-variable intervention. It shows that improving both models can widen their loss difference.

\begin{table}[t]
\centering
\small
\caption{Inverse-frequency loss weighting with Standard BPE (TinyStories, seed 42, original rare rule). Losses and gaps are nats per target. Weighted runs use retuned learning rates for both optimizers.}
\label{tab:reweight}
\begin{tabular}{lrrrrr}
\toprule
Loss & AdamW CE & SGD CE & AdamW rare CE & SGD rare CE & Rare gap \\
\midrule
Unweighted & 1.945 & 2.009 & 10.466 & 12.063 & 1.597 \\
Moderate weighting & 1.897 & 1.960 & 8.215 & 10.880 & 2.665 \\
Strong weighting & 1.883 & 1.952 & 8.736 & 11.384 & 2.648 \\
\bottomrule
\end{tabular}

\end{table}

\begin{figure}[t]
\centering
\includegraphics[width=\linewidth]{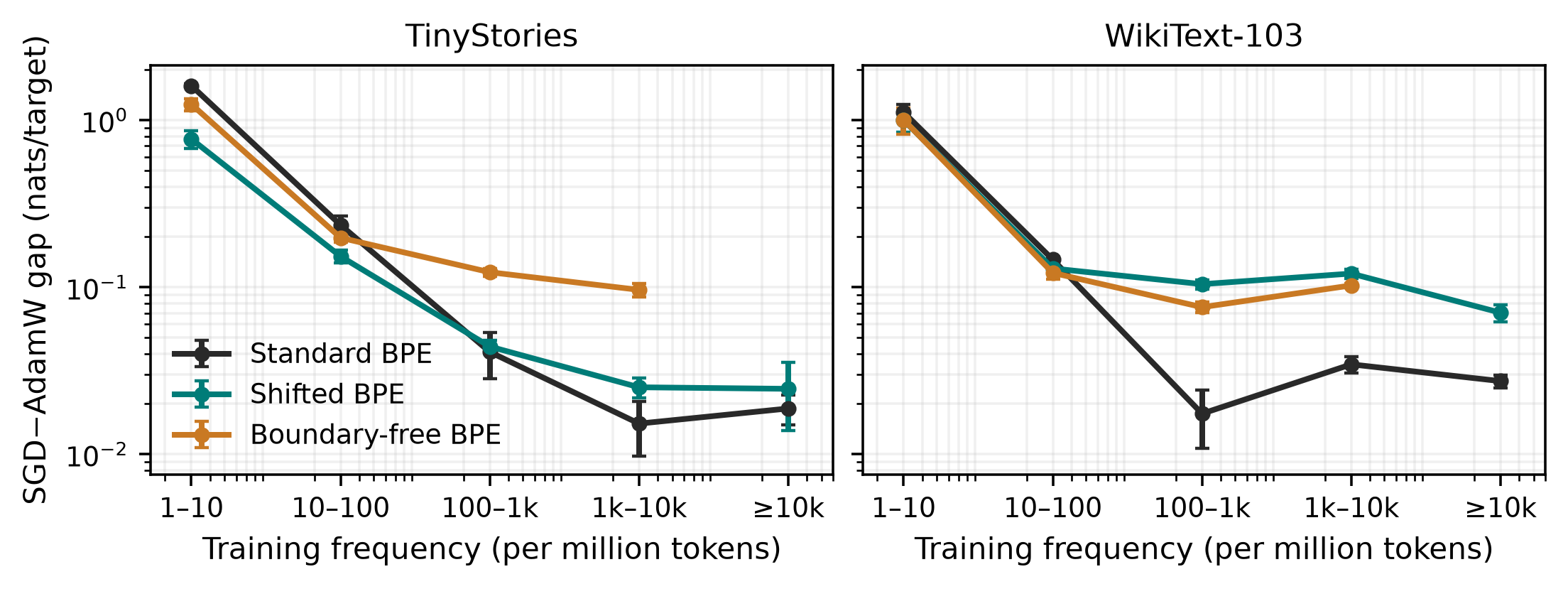}
\caption{SGD-minus-AdamW gaps (nats per target) by training frequency (occurrences per million tokens), three-seed mean $\pm$ SD. Bins require at least 30 validation targets in every seed; bins below one per million hold at most 0.12\% of targets. This view avoids a single rarity cutoff but still depends on binning.}
\label{fig:freq}
\end{figure}

\paragraph{Low-frequency tokens have larger gaps.}
The gap decreases strongly with training frequency, but tokenizers still differ within frequency bins. Figure~\ref{fig:freq} groups targets by their token's frequency in decades of occurrences per million training tokens, avoiding a single rare/non-rare cutoff. The bins and estimands were specified before this analysis. Similar frequency-binned losses have been used to study vocabulary size~\citep{chung2025exploiting}.

Across the displayed tokenizers, gaps fall from 0.8--1.6 nats in the 1--10-per-million bin to 0.02--0.12 above 100 per million. Standard's gap is generally larger in low-frequency bins; on TinyStories it exceeds Shifted's by 0.75--0.91 nats at 1--10 per million in every seed. At higher frequencies the variants' gaps are larger or similar. The Byte-Level and Unigram seed-42 checks, crossover ranges, and finer-bin exceptions appear in Appendix~\ref{app:repro}. Sharing a bin does not make frequencies or prediction events exactly equal.

A twofold decomposition separates the whole-validation difference into differences in bin shares and differences in gaps within bins. For Shifted versus Standard on WikiText-103, the within-bin component accounts for almost all of the difference ($-0.050$ to $-0.054$ of $-0.056$ nats, Standard minus Shifted). This is an algebraic description, not a causal attribution: frequency-bin composition alone does not reproduce the cross-tokenizer gap.

\begin{table}[t]
\centering
\small
\caption{Aligned-source-span diagnostic: Standard-minus-variant difference in optimizer gaps, in nats per source byte. Positive entries mean Standard has the larger SGD-minus-AdamW gap. Rarity is defined by each tokenizer's least frequent token in a segment (rare: below 10 per million; frequent: none below 100). Means use TinyStories seeds 42--44 and WikiText-103 seeds 42--43. Every displayed TinyStories estimate has the same sign in each seed. Column (a) uses all aligned source bytes for both tokenizers; (b) excludes uncovered bytes from Standard's denominator only, a sensitivity check rather than a common denominator. $^\ast$Fewer than 70 segments per seed. $^\dagger$Fewer than 35; per-seed estimates are reported in Appendix~\ref{app:repro}.}
\label{tab:segments}
\begin{tabular}{llrrrrr}
\toprule
 & & Std.\ rare, & Variant rare, & Both & \multicolumn{2}{c}{All aligned spans} \\
Corpus & Variant & var.\ freq. & Std.\ freq. & frequent & (a) & (b) \\
\midrule
TinyStories & Shifted & $+0.113$ & $-0.061$ & $-0.002$ & $-0.004$ & $-0.001$ \\
 & Boundary-free & $+0.075$ & $-0.055$ & $-0.010$ & $-0.007$ & $-0.003$ \\
\midrule
WikiText-103 & Shifted & $+0.086^\ast$ & --$^\dagger$ & $-0.029$ & $-0.022$ & $-0.019$ \\
 & Boundary-free & $+0.065^\ast$ & --$^\dagger$ & $-0.022$ & $-0.007$ & $-0.003$ \\
\bottomrule
\end{tabular}
\end{table}

\paragraph{On shared TinyStories source spans, rare tokens are associated with larger gaps.}
The rare-tail comparisons above select different text under each tokenizer. To compare the same source spans, we cut the overlapping scored portion of each document at shared token-end boundaries and retain complete segments. In the seed-42 TinyStories check, these segments capture 87--95\% of valid targets within each pair's overlap. We sum each model's existing target losses within each segment; the models retain their own tokenized contexts.

For a group of segments $G$, the primary score is
\begin{equation}
D_T(G)=\frac{\sum_{s\in G}\sum_{i\in I_T(s)}
[\ell_i(\theta_{{\rm SGD},T})-\ell_i(\theta_{{\rm AdamW},T})]}
{\sum_{s\in G} b(s)},
\label{eq:aligned}
\end{equation}
where $I_T(s)$ contains tokenizer $T$'s scored targets in segment $s$ and $b(s)$ is the segment's UTF-8 byte length. Thus the table reports $D_{\rm Std}(G)-D_{\rm Var}(G)$ on a shared source-byte denominator, not an average of segment-level ratios.

\textbf{The direction reverses with the rarity labels on TinyStories.} Where Standard uses a rare token and the variant uses only frequent tokens, Standard's gap is larger by 0.06--0.12 nats per byte. Where the variant uses a rare token and Standard uses only frequent tokens, the variant's gap is larger. Both directions hold in all three seeds for both pairs (Table~\ref{tab:segments}). These discordant-rarity groups are small: each covers less than 1\% of the aligned bytes. WikiText-103 has too few variant-rare/Standard-frequent segments for a reliable replication of that reversal; we do not infer a consistent direction there.

Across all aligned spans, the variants' point estimates are no smaller than Standard's under either denominator convention. The TinyStories Standard--Shifted difference becomes small when bytes not covered by Standard are excluded from Standard's denominator: at most 0.002 nats per byte. This secondary convention changes \emph{only Standard's denominator}; it does not make Standard model whitespace. Alignment fixes the source spans, not the modeled information. The scores use each model's canonical token sequence rather than marginal raw-text likelihood, and the rarity association is not a frequency intervention. Construction, exclusions, and sparse-cell estimates are detailed in Appendix~\ref{app:repro}.

\FloatBarrier
\subsection{Measured parameter updates}
\label{sec:updates}

\begin{table}[t]
\centering
\small
\caption{Median over 20 logged steps of the ratio between the mean relative update of rare embedding rows and that of an equally sized set of frequent rows. ``Original'' uses the original rare rule; ``1\%'' uses an equally sized low-count subset of the 1\%-mass set. Values below one mean rare rows change less, relative to their norm, than frequent rows. Fresh runs; seeds are the replication unit.}
\label{tab:updates}
\begin{tabular}{llcc}
\toprule
Seed & Tokenizer & AdamW ratio (original / 1\%) & SGD ratio (original / 1\%) \\
\midrule
42 & Standard & 0.2146 / 0.4043 & 0.0415 / 0.1305 \\
 & Shifted & 0.9453 / 0.9401 & 0.3292 / 0.2561 \\
43 & Standard & 0.2250 / 0.4187 & 0.0445 / 0.1335 \\
 & Shifted & 0.9546 / 0.9471 & 0.3311 / 0.2571 \\
44 & Standard & 0.2341 / 0.4091 & 0.0446 / 0.1279 \\
 & Shifted & 0.9668 / 0.9560 & 0.3346 / 0.2622 \\
\bottomrule
\end{tabular}

\end{table}

Table~\ref{tab:updates} reports the measured updates. Under Standard BPE, rare rows change far less relative to their norm than frequent rows: for the original rare set, the median ratio is 0.21--0.23 with AdamW and 0.04 with SGD. Under Shifted BPE the ratios are 0.95--0.97 with AdamW and 0.33 with SGD. With the equally sized 1\%-mass subset, which contains only observed tokens, Standard's ratios rise to 0.40--0.42 (AdamW) and 0.13 (SGD) while Shifted's stay at 0.94--0.96 and 0.26. The direction holds for all three seeds, both optimizers, and both rare sets, and AdamW's ratio exceeds SGD's in every tokenizer, seed, and set. Subtracting AdamW's immediate decoupled weight-decay component from the recorded step changes the medians by less than 0.01, and excluding the final, near-zero-learning-rate step changes them only slightly (Appendix~\ref{app:repro}). In the same runs, the 1\%-mass rare gaps are 1.91--1.99 nats for Standard and 0.40--0.42 for Shifted, while the whole-validation gaps are 0.049--0.053 and 0.053--0.058. The update pattern therefore coexists with similar or slightly larger whole-validation gaps under Shifted BPE.

Unlike raw gradient norms, these measurements describe actual parameter changes: rare embedding rows receive much smaller relative updates than frequent rows under Standard BPE, most strongly with SGD. It does not identify why. The rows are tied, so input-embedding and output-class updates cannot be separated; changing the tokenizer also changes which rows are rare and what they represent. A ratio closer to one describes a different allocation of updates, not better learning.

\subsection{Sensitivity to batch size, learning rate, and window width}
\label{sec:settings}

\begin{table}[t]
\centering
\footnotesize
\caption{Batch-size and SGD learning-rate sensitivity (TinyStories, seed 42, 10,000 steps; AdamW peak LR fixed at $3\times10^{-4}$). $\Delta$CE is the whole-validation gap, $\Delta$rare uses the original rule, and $\Delta$1\% uses the 1\% mass budget; all are SGD minus AdamW within a tokenizer.}
\label{tab:sensitivity}
\begin{tabular}{lrrrrrrr}
\toprule
Tokenizer & Batch & SGD LR & AdamW CE & SGD CE & $\Delta$CE & $\Delta$rare & $\Delta$1\% \\
\midrule
Standard & 64 & 0.10 & 1.924 & 1.978 & 0.054 & 1.533 & 1.947 \\
 & 32 & 0.10 & 2.041 & 2.084 & 0.044 & 0.871 & 1.663 \\
 & 64 & 0.05 & 1.924 & 2.148 & 0.224 & 1.696 & 3.262 \\
 & 64 & 0.20 & 1.924 & 1.901 & $-0.023$ & 1.273 & 1.170 \\
\midrule
Shifted & 64 & 0.10 & 2.456 & 2.517 & 0.062 & 0.351 & 0.411 \\
 & 32 & 0.10 & 2.650 & 2.708 & 0.058 & 0.297 & 0.344 \\
 & 64 & 0.05 & 2.456 & 2.893 & 0.437 & 1.361 & 1.471 \\
 & 64 & 0.20 & 2.456 & 2.365 & $-0.090$ & $-0.095$ & $-0.071$ \\
\bottomrule
\end{tabular}

\end{table}

A separate seed-42 run varied the batch size (64 versus 32) and the SGD peak learning rate (0.05, 0.1, 0.2) while keeping AdamW at $3\times10^{-4}$ (Table~\ref{tab:sensitivity}; its batch-64 baseline differs slightly from the main grid, so all comparisons use the run's own pairs). Shifted's rare gap is smaller than Standard's at every setting, but gap sizes depend strongly on the learning rate. At SGD learning rate 0.2, SGD overtakes AdamW on whole-validation loss for both tokenizers, and Shifted's rare gap becomes negative while Standard's stays large. Batch 32 narrows the rare gaps but worsens overall loss for both optimizers; at a fixed step count it also halves the number of training documents seen. AdamW's learning rate was fixed in this check.

\begin{table}[t]
\centering
\footnotesize
\caption{Shifted BPE window width (TinyStories, seeds 42/43, main recipe): token-distribution entropy $H$ (nats), realized vocabulary size, whole-validation gap, 1\%-mass rare gap, and its number of validation targets. Width 3 realizes fewer than 10,000 IDs and therefore a smaller model.}
\label{tab:windows}
\begin{tabular}{rccccc}
\toprule
Width & $H$ s42/s43 & $|V|$ s42/s43 & $\Delta$CE s42/s43 & $\Delta$1\% s42/s43 & 1\% targets s42/s43 \\
\midrule
3 & 6.883/6.883 & 9,618/9,571 & .029/.022 & 1.100/1.065 & 11,676/11,835 \\
4 & 7.994/7.994 & 10,000/10,000 & .053/.054 & .399/.424 & 12,052/12,230 \\
5 & 8.230/8.231 & 10,000/10,000 & .134/.128 & .399/.388 & 12,164/12,051 \\
8 & 8.111/8.110 & 10,000/10,000 & .171/.167 & .378/.365 & 12,233/12,362 \\
\bottomrule
\end{tabular}

\end{table}

For the window width (Table~\ref{tab:windows}), we retrained Shifted BPE at widths 3, 4, 5, and 8 for two seeds with a common data order. Width 3 has a much larger 1\%-mass rare gap than widths 4, 5, and 8, which are similar to one another, while the whole-validation gap grows with width. Entropy is not monotone in width, and widths 4 and 5 have similar rare gaps despite different entropies. Width 3 also realizes a smaller vocabulary, so it changes model size as well as segmentation.

\section{Discussion}
\label{sec:discussion}

\paragraph{What the results support.}
The Standard--Shifted rare-target ordering is not confined to the original mask: it persists after excluding sample-unseen types, across a hundredfold range of mass budgets, on both corpora, for three seeds, and after normalization by AdamW's rare loss. Yet at 10,000 steps a smaller selected-tail gap coexists with a larger mean whole-validation gap. Reweighting illustrates the complementary point: both optimizers improve on rare targets while their gap grows. Neither a small nor a shrinking gap is, by itself, evidence of better learning.

Frequency-binned and aligned-span analyses sharpen this interpretation. Low-frequency targets tend to have larger gaps within each tokenizer, but the gap also differs across tokenizers within frequency bins. On aligned TinyStories spans, the larger gap is associated with the tokenizer assigning a rare token to that span. The update measurements identify a further difference in relative row changes. These observations locate the measured disadvantage without isolating its cause. They complement evidence that a near-uniform vocabulary need not eliminate Adam's advantage~\citep{zhang2026beyond}.

\paragraph{Higher entropy need not mean a smaller gap.} On TinyStories, Byte-Level BPE has slightly higher entropy than Standard (5.832 versus 5.777) but a larger original-rule gap (2.069 versus 1.597). Unigram's negative original-rule result rests on four targets. Widths 4 and 5 have similar rare gaps despite different entropies, and width 8 has lower entropy than width 5. The linear-bigram theory concerns a power-law exponent~\citep{kunstner2025scaling}, not an entropy law across changing vocabularies and contexts; Appendix~\ref{app:repro} reports descriptive rank-frequency slopes.

Common mass budgets still select different kinds of targets. At the 1\% budget in seed 42, 76\% of Shifted's rare TinyStories targets and 72\% on WikiText-103 begin inside a word, compared with 11\% and 25\% for Standard. Their lengths and AdamW losses also differ. Word-initial and per-byte diagnostics retain the rare-gap ordering (Appendix~\ref{app:repro}), but these are descriptive controls, not a matched-difficulty causal comparison.

\paragraph{What alignment does and does not control.}
Aligned segments compare the same source spans, improving on separately selected tails. They do not equate the probability events: tokenizers represent different information, Standard discards whitespace, and canonical-tokenization likelihood need not equal marginal likelihood over tokenizations~\citep{cao2021you}. The primary denominator in Eq.~(\ref{eq:aligned}) is shared; the alternative whitespace convention is a sensitivity analysis. We do not use either to rank raw-text model quality. Pairwise aligned domains also differ, so a Standard--Shifted contrast and a Standard--boundary-free contrast need not refer to the same complete set of spans.

\paragraph{Causality, tuning, and scope.}
Changing the tokenizer changes token frequencies, segmentation, contexts, and the amount of text each model sees, all at once. A frequency-specific mechanism is therefore not identified. Our main results concern one small architecture and a fixed 10,000-step recipe on two English corpora; the sensitivity studies change selected settings, not all of them jointly. AdamW is fixed in the reported SGD learning-rate sweep, which can reverse the overall gap. Inverse-frequency runs are separately retuned. Tied input/output rows further limit the update interpretation. Fixed-vocabulary interventions, text-matched training, and broader optimizer tuning would address different unresolved questions.

\section{Conclusion}
Under the tested GPT-2 recipe, tokenizer choice substantially changes rare-target optimizer gaps. The Standard--Shifted ordering persists across the tested mass budgets in absolute and AdamW-relative units, but not under every rarity rule. At 10,000 steps, both variants have larger mean whole-validation gaps; a separate 20,000-step run gives nearly equal Standard--Shifted overall gaps. The frequency, aligned-span, and update analyses locate associations without identifying a frequency mechanism. Rare-target gaps should be reported with their units, selected populations, whole-validation behavior, and training budget. A smaller tail gap alone is not an optimization improvement.

\bibliographystyle{icomp2026_conference}
\bibliography{refs}

\clearpage
\appendix

\section{Reproducibility and measurement details}
\label{app:repro}

\paragraph{Checkpoint identity.}
The main grid covers five tokenizers, two corpora, and seeds 42--44 (60 runs, all with final histories at step 10,000). Before re-evaluating a saved checkpoint under new rare masks, we require its tokenizer to reproduce the saved entropy and both optimizers' re-evaluated overall and original-rule rare losses to match the saved training-time values within $10^{-5}$ nats. Re-evaluating the seed-42 checkpoints reproduces these values to better than $3\times10^{-7}$ for nine tokenizer/corpus pairs; a recovered TinyStories boundary-free tokenizer passes within $4.7\times10^{-6}$. The seed-43 tokenizer files were not preserved with the runs (a later run reused their paths); we deterministically retrained them from the sampled texts, and they pass the same checks. Of the 30 seed/corpus/tokenizer pairs, 29 pass; WikiText-103 seed-43 Unigram is excluded: an entropy-matching reconstruction misses its saved AdamW loss by about 0.002, and the retained tokenizer fails the entropy check. The historical run records do not pin an immutable dataset revision; reconstructed sample hashes and endpoint checks establish local pairing, not the exact data release. The 18 pairs used for the mass-budget grid (Standard, Shifted, and boundary-free BPE; both corpora; three seeds) all pass.

\paragraph{Rarity-rule details.}
Across all 90 tokenizer/corpus/seed/budget selections, the realized training mass never exceeds the budget. Mass budgets break count ties by token ID. A different rule, the bottom 20\% of \emph{observed} types (not the original rule, which also includes unseen IDs), gives TinyStories seed-42 Unigram 259 validation targets and a gap of $+1.299$ with ties broken by first occurrence; with ties broken by ID, the rule gives three-seed mean gaps of 2.1249 (Standard) versus 0.3855 (Shifted) on TinyStories and 0.5862 versus 0.2256 on WikiText-103, and the rule still selects about 0.11\% versus 2.23\% of TinyStories training occurrences. As a selection check at seed 42, we counted supervised target IDs after the 128-token cap across all 200,000 training texts: the 1\% masks cover 0.952\%/0.956\% of these targets on TinyStories and 1.016\%/1.020\% on WikiText-103 (Standard/Shifted). Reselecting the 1\% masks from the capped counts changes type membership (Jaccard overlap 90\%/48\% on TinyStories, 70\%/61\% on WikiText-103) and gives rare gaps of 2.031/0.447 and 0.764/0.270.

\begin{table}[h]
\centering
\small
\caption{Per-seed conditional rare-target gaps (SGD minus AdamW, nats) at the 1\% mass budget and the number of seed-42 validation targets. WikiText-103 seed-43 Unigram is excluded (Appendix~\ref{app:repro}). The five-budget grid in Section~\ref{sec:mass} covers Standard, Shifted, and boundary-free BPE.}
\label{tab:perseed}
\begin{tabular}{llrrrr}
\toprule
Corpus & Tokenizer & Seed 42 & Seed 43 & Seed 44 & Targets (s42) \\
\midrule
TinyStories & Standard BPE & 2.039 & 1.998 & 1.971 & 11,619 \\
 & Byte-Level BPE & 1.988 & 1.927 & 1.908 & 11,605 \\
 & Unigram & 1.221 & 1.116 & 1.196 & 12,094 \\
 & Shifted BPE & 0.429 & 0.486 & 0.407 & 12,052 \\
 & Boundary-free BPE & 0.438 & 0.503 & 0.472 & 10,935 \\
\midrule
WikiText-103 & Standard BPE & 0.727 & 0.690 & 0.712 & 1,615 \\
 & Byte-Level BPE & 0.600 & 0.710 & 0.649 & 1,636 \\
 & Unigram & 0.772 & -- & 0.715 & 1,610 \\
 & Shifted BPE & 0.267 & 0.324 & 0.280 & 1,861 \\
 & Boundary-free BPE & 0.321 & 0.377 & 0.345 & 1,746 \\
\bottomrule
\end{tabular}

\end{table}

\paragraph{Shifted BPE implementation.}
The Shifted BPE tokenizer is built with the Hugging Face \texttt{tokenizers} library as follows (variable names simplified, window size 4); the same object is used for training and for encoding new text:
{\footnotesize
\begin{verbatim}
tok = Tokenizer(models.BPE(unk_token=UNK))
tok.normalizer = normalizers.Lowercase()
tok.pre_tokenizer = pre_tokenizers.Split(Regex(".{1,4}"),
                                         behavior="isolated")
trainer = trainers.BpeTrainer(vocab_size=10000,
                              special_tokens=SPECIAL)
tok.train_from_iterator(texts, trainer=trainer)
\end{verbatim}
}
Each regex match (up to four consecutive non-newline characters, taken left to right without overlap) is a separate pre-token, and BPE merges never cross pre-token boundaries.

\paragraph{Frequency bins.}
The frequency-binned analysis uses the same 18 per-ID histograms as the mass-budget grid; its protocol (decade bins, a 30-target support rule, and the decomposition) was written before it was run. The per-bin gaps reproduce each checkpoint's whole-validation gap exactly when weighted by bin shares. For the decomposition, bins with fewer than 30 targets are merged upward. Differences $\Delta_{\rm Std}-\Delta_{\rm Var}$ in whole-validation gap (three-seed means) split into bin-share and within-bin parts as follows, with the range over the two possible reference tokenizers. TinyStories, Shifted: total $-0.005$, bin-share $-0.018$ to $-0.023$, within-bin $+0.013$ to $+0.018$. TinyStories, boundary-free: total $-0.083$, bin-share $-0.018$ to $-0.040$, within-bin $-0.043$ to $-0.065$. WikiText-103, Shifted: total $-0.056$, bin-share $-0.002$ to $-0.006$, within-bin $-0.050$ to $-0.054$. WikiText-103, boundary-free: total $-0.039$, bin-share $-0.004$ to $+0.005$, within-bin $-0.034$ to $-0.044$. A post hoc check with quarter-decade bins, in which both tokenizers' mean log frequency agrees within about 0.02 in most bins, locates the crossovers reported in Section~\ref{sec:overall}: within the 10--100 per million decade, Standard's gap is larger below about 20--60 per million and smaller above it on WikiText-103 (both variants) and for boundary-free BPE on TinyStories. Natural-spline fits with a type-level bootstrap give crossings in the same range, but the fitted location moves with the number of spline knots (for Standard versus Shifted on TinyStories, from about 50 to several hundred per million at similar fit quality), so we report only the sign pattern and a rough range. The same broad sign pattern holds when frequency is measured per million training bytes instead of tokens. Under the reported frequency-count noise calculation, estimated reliability exceeds 0.998. It also shows one low-frequency exception: at 1--3 occurrences per million on TinyStories, boundary-free BPE's gap exceeds Standard's in all seeds.

\paragraph{Tokenizer representation.}
Standard BPE and Unigram emit no token for whitespace; on the saved TinyStories tokenizers, \texttt{a cat} and \texttt{acat} receive identical IDs. None of the tokenizers configures a decoder. WikiText-103 contains literal \texttt{<unk>} markers (12,534 in the seed-42 frequency sample, 1,657 in validation); Standard, Unigram, and Shifted BPE map the marker to a reserved ID (1,293/1,202/1,133 active validation targets), while the byte-level variants tokenize it as text. TinyStories Unigram's 7,933-ID vocabulary gives a smaller embedding layer than the 10,000-ID models.

\paragraph{Byte-normalized metrics.}
We withdraw the submitted bits-per-byte comparisons. The aligned-span nats-per-byte diagnostic in Eq.~(\ref{eq:aligned}) instead uses explicit source offsets and byte counts. Isolated-token decoded lengths need not sum to raw-text bytes, whitespace-discarding tokenizers do not invert raw text, and after 128-token truncation the retained validation prefixes cover different fractions of the raw bytes (about 62\% versus 55\% on TinyStories and 72\% versus 59\% on WikiText-103, Standard versus Shifted).

\paragraph{Segmentation rate.}
Raw UTF-8 bytes per encoded token on the TinyStories frequency sample are 4.26 (Standard), 4.12 (Byte-Level), 3.13 (Unigram), 3.74 (Shifted), and 6.38 (boundary-free); on WikiText-103 they are 4.49, 4.31, 3.94, 3.37, and 4.87. These describe full encodings, not equal amounts of text scored after the cap.

\paragraph{Frequency-bin detail.}
At seed 42, Byte-Level BPE and Unigram broadly track Standard's curve. On TinyStories their gaps are within 0.1 nats of Standard's in supported bins above one per million (0.22 and 0.24 versus 0.24 at 10--100 per million). On WikiText-103 they are close above 10 per million; Unigram is smaller at 1--10. Above 100 per million, Shifted exceeds Standard by 0.04--0.09 nats on WikiText-103 and boundary-free exceeds Standard by 0.07--0.10 on TinyStories; Standard and Shifted differ by less than 0.015 on TinyStories. Post hoc quarter-decade bins put most crossovers roughly at 15--70 occurrences per million, but the Standard--Shifted TinyStories crossing is not well determined: the gaps remain within a few hundredths of a nat above about 50 per million. These are broad-bin comparisons with finer-bin exceptions, not a pointwise ordering at every frequency.

\paragraph{Rank-frequency slopes.}
On positive-count seed-42 types, least-squares log-count/log-rank slope magnitudes for ranks 101--1,000 are 1.354 versus 0.762 on TinyStories and 0.838 versus 0.762 on WikiText-103 (Standard/Shifted). For ranks 1,001--5,000 they are 2.014 versus 1.129 and 1.010 versus 0.934. These are descriptive rank-range slopes, not fitted and validated power-law models.

\paragraph{Rare-target composition and per-byte checks.}
At the 1\% budget (seed 42), many Shifted rare targets are four-character windows beginning inside a word and crossing a word boundary. AdamW's TinyStories CE for these targets is 4.23 nats, versus 6.95--7.55 for Standard's rare targets. This is compatible with a composition difference; it is not a decomposition of its causal contribution. Among word-initial rare targets, the gap is 2.04 versus 0.48 nats on TinyStories and 0.52 versus 0.28 on WikiText-103 (Standard/Shifted). Per byte covered by the respective rare targets, TinyStories AdamW losses average 1.30 versus 1.26 nats across seeds. The rare-gap ordering remains in each seed on both corpora: three-seed mean gaps are 0.34/0.12/0.07 on TinyStories and 0.13/0.08/0.06 on WikiText-103 (Standard/Shifted/boundary-free). These separately selected rare spans are not the common groups in Eq.~(\ref{eq:aligned}).

\paragraph{Aligned-span construction and support.}
The analysis reuses per-target losses and source offsets; it does not score a new tokenization. Complete segments are formed between token-end boundaries shared by a pair, within their overlapping scored region. Leading/trailing portions that cannot form a complete common segment are not included. In the seed-42 TinyStories check, retained targets as a fraction of valid targets \emph{within the overlap} are 95.08\%/94.91\% for Standard/Shifted and 87.47\%/93.18\% for Standard/boundary-free. These are target-coverage fractions, not coverage of every raw validation byte. WikiText segments overlapping literal \texttt{<unk>} markers are excluded because tokenizer handling differs. Table~\ref{tab:segments} uses TinyStories seeds 42--44 and WikiText seeds 42--43.

A segment is rare for a tokenizer when its least frequent token has frequency below 10 per million, and frequent when none of its tokens is below 100 per million. Intermediate-frequency and both-rare segments contribute to the all-aligned-spans total but are not displayed as discordant-rarity cells. The Standard-rare/variant-frequent groups cover 0.27--0.70\% of aligned TinyStories bytes; the reverse groups cover 0.05--0.09\%. Eq.~(\ref{eq:aligned}) pools losses and byte counts before division. In Table~\ref{tab:segments}(b), only Standard's denominator excludes bytes not covered by its valid targets; this is not a likelihood correction or a shared modeled-byte denominator.

For the under-supported WikiText variant-rare/Standard-frequent cells, the Standard-minus-variant point estimates are $-0.13370$ and $-0.12144$ nats per byte for Shifted (9 and 7 segments, seeds 42/43), versus $-0.24566$ and $+0.27081$ for boundary-free (33 and 29 segments). The latter pair reverses sign. The main table therefore makes no replicated WikiText role-reversal claim. For TinyStories Standard--Shifted, excluding Standard's uncovered bytes gives all-span differences of $-0.00085$, $-0.00007$, and $-0.00192$ at seeds 42/43/44: the small point estimates should not be described as a substantial separation.

\paragraph{Update measurement.}
Each seed of the update experiment trained four models (two tokenizers, two optimizers) from one fixed source version. Recording was checked to leave training unchanged: traced and untraced three-step runs matched exactly. All 12 final checkpoints were independently reloaded and reproduce their final losses within $8.2\times10^{-6}$ nats. The first scheduled step has learning rate zero, so every row's relative change is zero and the rare-to-frequent quotient is undefined ($0/0$); it is excluded. The final scheduled learning rate is near floating-point resolution. The ``1\%'' rows use an equally sized low-count subset of the 1\%-mass set so that the rare and frequent groups have the same size; it is not the full set used for the rare-target gaps. Subtracting AdamW's immediate decoupled weight-decay component from each recorded step (without retraining), the original-rule medians become 0.2209/0.2298/0.2381 (Standard) and 0.9444/0.9536/0.9660 (Shifted) for seeds 42/43/44. Excluding the final step at seed 44 gives Standard 0.2300 (AdamW) and 0.0449 (SGD), and Shifted 0.9638 and 0.3372.

\paragraph{Training horizon.}
A separate validated seed-42 TinyStories run retrained Standard and Shifted BPE with both optimizers, with the cosine schedule and warmup spanning 20,000 steps. At 20,000 steps the 1\% rare-target gaps were 1.731 (Standard) and 0.342 (Shifted) nats, while the whole-validation gaps were nearly equal (0.034 nats each). The Standard--Shifted rare-target ordering persisted, but their whole-validation gaps were nearly equal at this horizon. Boundary-free BPE was not tested in this run.

\paragraph{Code Availability.} The source code of experiments is published on GitHub: https://github.com/jian-shi1/Tokenizer-Choice-and-the-Measured-AdamW-SGD-Gap-in-Small-Language-Models 

\end{document}